\pdfoutput=1
\documentclass[letterpaper]{article} % DO NOT CHANGE THIS
\usepackage[preprint]{aaai2027}  % DO NOT CHANGE THIS
\usepackage[hyphens]{url}  % DO NOT CHANGE THIS
\usepackage{graphicx} % DO NOT CHANGE THIS
\usepackage{natbib}  % DO NOT CHANGE THIS AND DO NOT ADD ANY OPTIONS TO IT
\usepackage{caption} % DO NOT CHANGE THIS AND DO NOT ADD ANY OPTIONS TO IT
\usepackage{amsmath}
\usepackage{booktabs}

\title{Debate, Distill, Deploy: LLM-Generated Product Titles in Web-Scale E-Commerce Advertising}
\author{
    Pradyumna Narayana,
    Raghav Lagisetty,
    Nathakorn Nophakunvijai,\\
    Sarvjeet Singh,
    Avani Devarasetty
}
\affiliations{
    Google\\
    \{pradyn, raghavl, nophakun, sarvjeet, avanid\}@google.com
}

\begin{document}

\maketitle

\begin{abstract}
Large language models (LLMs) can tailor Product Listing Ad (PLA) titles to foreground catalog attributes relevant to a shopper's query, yet invoking an LLM inside a live ad auction violates strict latency and compute budgets. We present AI Retail Ads (AIRA), a deployed production system that generates a reusable inventory of candidate titles offline, validates their factual and brand integrity, indexes compact query-cohort shortlists via PLA Asset-Centric Storage and Selection (PASS), and selects the final title online against the exact query. The original merchant title competes directly in final selection; a generated alternative is served only when it outscores the catalog baseline. Deployed across five English-speaking markets, millions of products, and billions of impressions, AIRA's generated titles win over half of eligible competitions and deliver statistically significant gains in clicks and long clicks (exact magnitudes and traffic allocations are withheld).

Operating AIRA at web scale required solving four coupled problems. Multi-Agent Debate (MAD) optimizes a single static prompt on a smaller generator, achieving $2.00\times$ the offline predicted click-through-rate (pCTR) lift of a four-path larger-model baseline with $97.5\%$ fewer catalog accelerator-hours. Oracle distillation compresses a multi-call frontier Teacher into a production autorater reaching $95\%$ overall in-distribution recall and $100\%$ observed severe-error recall on in- and out-of-distribution benchmarks at $146\times$ the throughput of the initial frontier judge. PASS clusters historical queries into intent cohorts offline and resolves shortlists for $93.5\%$ of eligible opportunities within tail-latency limits. Finally, live serving exposes an Optimizer's Curse: maximizing pCTR over generated titles concentrates overprediction in winners ($2.9\times$ merchant-retained error observationally; $2.0\times$ winner error under randomized inventory expansion) and elevates short clicks, which AIRA mitigates by pairing pCTR with predicted Landing Page Experience (pLPE) in a pool-relative selector validated in a randomized online experiment.
\end{abstract}

\section{Introduction}\label{sec:intro}

A Product Listing Ad (PLA) has little text in which to identify a product and communicate relevance to a shopper's current query. Merchant-provided titles already perform product identification well: they are grounded in catalog data, broadly descriptive, and refined across diverse shopping intents. Their limitation stems from static generality. One general-purpose title cannot foreground every useful attribute, compatibility constraint, material specification, or use case across heterogeneous queries \citep{hirsch2025title}. For example (using an illustrative synthetic item), a merchant title ``Ceramic Coffee Grinder, Matte Black'' leaves key catalog-description attributes unmentioned, such as 38 grind settings (espresso to French press), USB-C charging, and a compact travel body. Because PLA display cards truncate long strings, one static title cannot surface every facet; grounded alternatives can emphasize ``Espresso \& French Press Ceramic Coffee Grinder (38 Settings)'' for a brew-method query or ``Compact USB-C Travel Ceramic Coffee Grinder'' for a portability query. Prior work generates tailored product titles using adversarial or attention-based sequence models \citep{wang2020selling,zhu2022dha,zhang2024crosslingual}; modern large language models (LLMs) extend this capability by generating faithful alternative titles that emphasize distinct facets of the same item \citep{liu2025marketing,wang2025diversity}. Executing fresh LLM inference for every live query-product pair, however, would place generative decoding directly on the auction-time critical path.

AI Retail Ads (AIRA) resolves this constraint by decoupling offline candidate creation from online query-specific selection. Offline, AIRA generates and validates a reusable inventory of roughly 30 title alternatives per product and compresses that inventory into compact intent-conditioned shortlists. Online, AIRA retrieves the shortlist matching the live query's intent cohort and scores those candidates alongside the original merchant title against the exact user query. Having generated candidates compete directly against the merchant title in the final stage ensures that generated text is shown only when it outscores the catalog baseline for that exact request.

Removing LLM decoding from the live request shifts the engineering burden onto four connected production problems:

\paragraph{Generation quality and cost.}
AIRA had to outperform an already mature production baseline in which four prompting paths on a larger LLM were tuned over several quarters through automatic prompt-optimization frameworks such as GEPA \citep{agrawal2026gepa} and APEX \citep{wang2026apex}, combined with domain-expert iteration, to produce 20--32 titles per product. Multi-Agent Debate (MAD) starts from one incumbent production prompt and refines it offline through blind persona critiques, peer rebuttal, architectural synthesis, and a stagnation circuit breaker, compiling the result into one static prompt on a smaller generator (Section~\ref{sec:generation}).

\paragraph{Scalable content integrity.}
Even fluent, query-relevant titles can introduce unsupported attributes, alter pack counts or model identifiers, or invert brand-compatibility relations. Combined minor, major, and severe integrity errors occur in below $1\%$ of generated titles, yet asymmetric downstream risk demands high recall and high evaluation throughput: a missed fabrication misrepresents the product, whereas rejecting a borderline candidate leaves remaining validated alternatives and the merchant fallback intact. AIRA co-develops a multi-call frontier Teacher with domain experts, distills it into a fast production autorater evaluated on 10K in-distribution (ID) and 10K out-of-distribution (OOD) benchmarks, and backs it with a five-month, 3M-example post-gate OOD audit (Section~\ref{sec:integrity}).

\paragraph{Auction-time serving latency.}
Scoring all $\sim$30 validated alternatives per product inside the live ranker crosses the platform's tail-latency review threshold without statistically significant gains in user metrics over a compact shortlist. PLA Asset-Centric Storage and Selection (PASS) combines behavioral co-click similarity with semantic query representations to build hierarchical intent cohorts offline, replays production scorers to store top-$k$ product-cohort shortlists, and resolves shortlists online before exact-query rescoring (Section~\ref{sec:pass}).

\paragraph{Selection under prediction error.}
Because the production predicted click-through-rate (pCTR) model was trained primarily on mature merchant titles, maximizing $\hat{p}_i = p_i + \epsilon_i$ over distribution-shifted generated titles systematically selects positive estimation error $\epsilon_i$, a deployed instance of the \emph{Optimizer's Curse} related to the classical winner's curse \citep{thaler1988winner,lee2018winner}. Under pCTR-only selection, elevated winner overprediction coincides with increased short clicks; pairing pCTR with predicted Landing Page Experience (pLPE) via a pool-relative rule validated in a randomized online experiment brings pCTR selection bias near zero and curbs that short-click increase (Section~\ref{sec:selection}).

Across five English-speaking markets (US, UK, CA, AU, NZ), millions of products, multiple months, and billions of impressions, AIRA's generated titles win more than half of eligible competitions and deliver statistically significant improvements in clicks and long clicks (clicks with sustained post-click dwell time). Our contributions are: (1) an end-to-end deployed architecture for reusable, query-adaptive LLM ad titles under web-scale cost, integrity, and latency constraints; (2) a transferable scaling pattern that compiles expensive offline reasoning and search into compact serving state: one optimized prompt, a distilled autorater, and cohort-indexed shortlists; and (3) observational and randomized characterization of the Optimizer's Curse in live generative selection, paired with a deployed engagement-aware mitigation.

\section{Related Work}\label{sec:related}

\paragraph{Ad generation and prompt optimization.}
Early product-title generation used pre-LLM sequence models, including user-sensitive short-title compression \citep{wang2020selling} and discriminative hierarchical attention \citep{zhu2022dha}, while subsequent work extends to cross-lingual summarization \citep{zhang2024crosslingual} and LLM marketing workflows \citep{liu2025marketing}. Recent industrial studies align ad text and visual creatives directly to CTR via online preference optimization or joint quality-diversity training \citep{chen2025ctrtext,wang2025diversity,chen2025ctrimage}. Because AIRA generates reusable catalog assets offline, we optimize a static prompt for a frozen smaller generator against a multi-path production inventory already tuned with Automatic Prompt Optimization (APO) methods including textual-gradient search \citep{pryzant2023apo}, GEPA \citep{agrawal2026gepa}, and APEX \citep{wang2026apex}, adapting multi-agent debate \citep{du2024debate} to resolve competing factual grounding and diversity goals.

\paragraph{Creative pre-ranking and evaluator distillation.}
Multi-creative ranking and pre-ranking limit candidate growth in large-scale ad serving \citep{wang2021hybrid,lin2022joint}. PASS extends two-stage candidate narrowing to open-vocabulary generated title pools where dozens of per-product alternatives must clear a factual gate and route within tight millisecond budgets. Separately, LLM-as-a-judge research shows that frontier models provide capable semantic evaluations but incur high cost and position sensitivity, motivating distillation into compact classifiers \citep{zheng2023judging,chan2023clair,zhu2025judgelm}. AIRA pairs iterative human--LLM rubric co-development and multi-permutation Teacher voting with recall-tuned distillation and continuous OOD auditing.

\paragraph{Selection under prediction error.}
Choosing the maximum over noisy estimates induces upward selection bias, formalized in the classical winner's curse and online experiment shrinkage literature \citep{thaler1988winner,lee2018winner,mudd2026breaking}. AIRA characterizes how this bias emerges in production when a mature pCTR scorer is maximized over distribution-shifted generated candidates, links winner overprediction to rapid post-click abandonment \citep{kim2014dwell}, and validates an online engagement-aware remedy.

\section{AIRA System Overview}\label{sec:overview}

\begin{figure}[t]
\centering
\includegraphics[width=\linewidth]{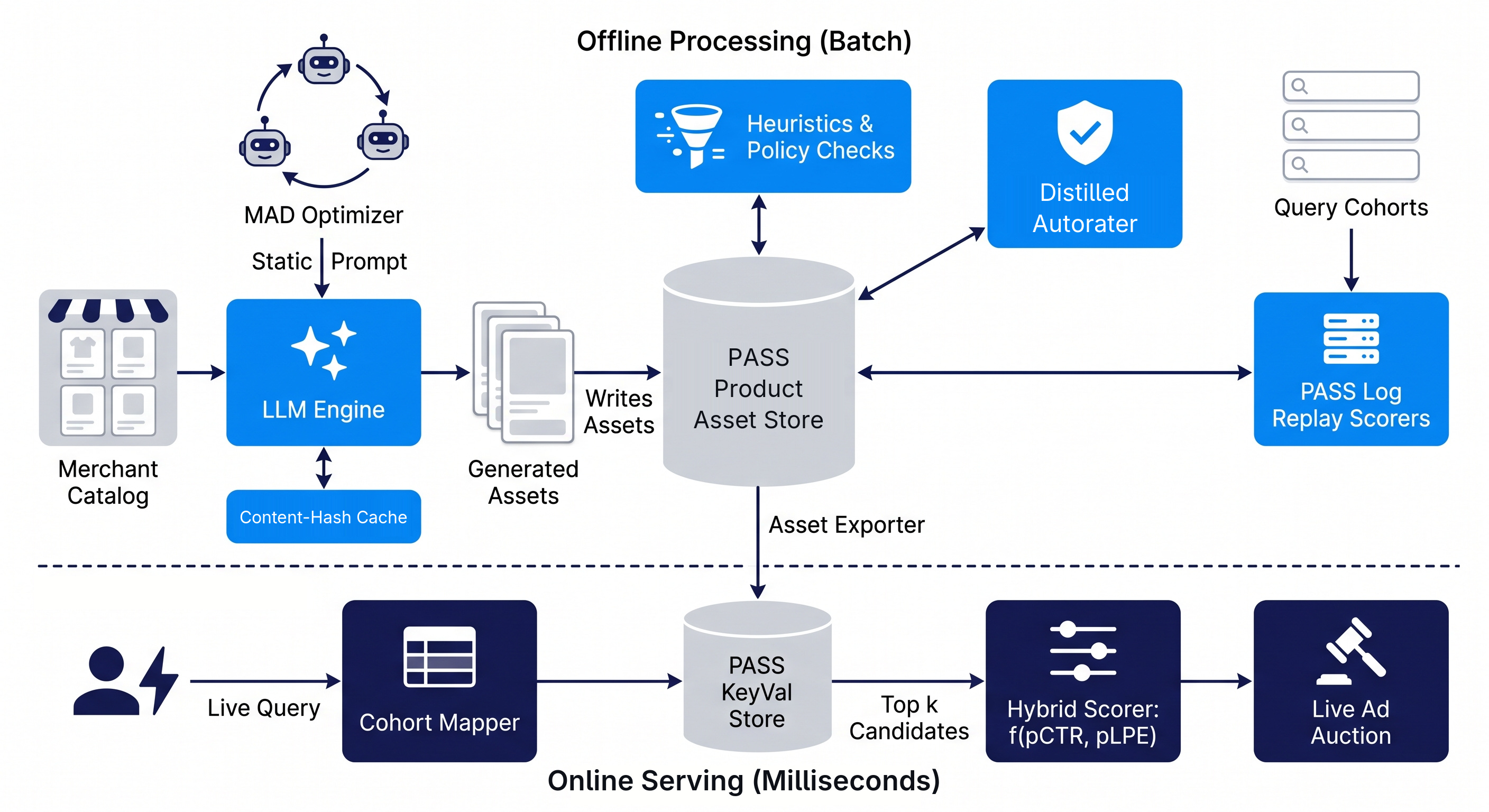}
\caption{AIRA end-to-end architecture. Offline batch pipelines execute MAD-guided title generation, policy and distilled-autorater filtering, and PASS cohort log-replay scoring; online serving maps the live query to a top-$k$ cohort shortlist within milliseconds and rescores candidates alongside the merchant title via a hybrid $(\mathrm{pCTR}, \mathrm{pLPE})$ selector upstream of the ad auction.}
\label{fig:architecture}
\end{figure}

AIRA builds and validates a multi-title inventory offline and reserves the live serving path strictly for exact-query discrimination (Figure~\ref{fig:architecture}). In the offline pipeline, merchant catalog records enter a smaller LLM governed by MAD's static prompt to produce roughly 30 diverse candidate titles per product. A deterministic content-hash cache skips regeneration whenever catalog attributes have not materially changed. Candidate titles pass deterministic structural checks, policy filters, and the distilled content-integrity autorater before entering product-centric asset storage.

PASS compresses that validated pool before any live request arrives. Offline, PASS clusters historical queries into product-relevant intent cohorts and replays historical impressions with production scoring features to export a top-$k$ shortlist per product-cohort pair into a low-latency KeyVal serving store. The shortlist size $k$ is configurable in production and held strictly constant within every reported experiment and baseline comparison so candidate-budget differences never confound quality or calibration measurements.

Online, an incoming query maps through the cohort hierarchy to fetch the precomputed top-$k$ shortlist in milliseconds. The exact live query is then reintroduced in the late-stage ranker, where retrieved candidates compete directly with the original merchant title under an engagement-aware scoring rule $f(\mathrm{pCTR}, \mathrm{pLPE})$. Title selection sits upstream of auction ranking: only the single winning title proceeds into the standard ad auction.

\section{Multi-Agent Debate for Offline Title Generation}\label{sec:generation}

The incumbent production stack assembled 20--32 titles per product across four larger-LLM prompting paths (5--8 titles per path), each refined over multiple quarters via GEPA \citep{agrawal2026gepa}, APEX \citep{wang2026apex}, and expert engineering. Replacing four larger-model calls with one smaller-model call required discovering a single prompt capable of outperforming the combined four-path inventory.

\subsection{Bounded Offline Debate and Circuit Breaking}\label{sec:mad}

MAD starts from one mature production prompt (not a manual union of the four incumbent prompts) and refines it across up to 20 offline meta-loops. Each round generates candidate batches over historical product-query contexts and routes them to independent, initially blind persona critics:
\begin{itemize}
\item \textbf{Grounding Guard} verifies every factual claim and specification against source merchant metadata.
\item \textbf{Diversity Advocate} audits leading tokens and full candidate sets for repetitive templates and narrow intent coverage.
\item \textbf{Attribute Miner} identifies high-utility catalog attributes omitted from current candidates.
\item \textbf{Copy and Formatting Critics} inspect readability, length bounds, and whether core product nouns appear early enough to survive display truncation.
\end{itemize}
Running critiques blindly first preserves disagreement when objectives collide; for example, aggressive attribute mining can introduce unsupported claims, while overly strict grounding rules can collapse candidates into near-duplicates. Critics then receive a shared peer docket in a \emph{rebuttal} phase \citep{du2024debate} to challenge or reconcile conflicting edits. A moderator separates consensus findings from unresolved trade-offs, a principal architect converts that diagnosis into a structural prompt blueprint, and a refinement agent writes the revised prompt. A fresh, memoryless blind multi-persona LLM panel (with a side-by-side moderator seeing only catalog inputs and anonymized incumbent versus candidate titles, without debate history or prompt text) scores the paired outputs to compute the in-loop side-by-side win rate; surviving prompts then undergo held-out evaluation under the frozen production pCTR scorer, reported in the next subsection. We treat the analogy to natural-language gradient descent \citep{pryzant2023apo} as operational intuition: persona critics supply directional textual feedback, rebuttal and synthesis construct a structured update, and retained failure memory prevents later loops from repeating rejected local edits while reusing effective diagnoses.

Iterative prompt search frequently stalls in local synonym or delimiter adjustments. MAD therefore retains prior scores, diagnoses, and prompts across loops and triggers a \emph{circuit breaker} whenever three consecutive loops fail to improve side-by-side win rate, rejecting failed candidates and rolling back to the incumbent prompt. When triggered, the circuit breaker inspects the retained trajectory, flags repeated local edits, and forces a structural rewrite instead of continuing local tweaks. Across 20-loop trajectories ($35\%$--$40\%$ overall candidate adoption), stagnation streaks trigger two to three plateau episodes per run. Forced structural overhauls are intentionally high-variance, so most post-trigger proposals fail blind side-by-side verification and roll back safely, especially late in a run near the quality ceiling. In a traced 20-loop run (breaking a plateau at round 13 and finalizing at round 14), 1 of 6 post-trigger proposals won adoption while late attempts in rounds 18--20 rolled back. Across activations that improved win rate, immediate side-by-side win rate rose by $14.6$ percentage points on average, with a traced maximum jump of $35.0$ percentage points when moving the core product noun into the first three words. After offline convergence, the multi-agent loop disappears: production runs one static prompt on the smaller generator emitting $\sim$30 titles per product.

\subsection{Matched Offline Evaluation and Ablations}\label{sec:mad-eval}

We evaluate the single smaller-model MAD path against the complete four-path larger-model baseline on the same frozen historical sample spanning millions of products and billions of query-product pairs, holding candidate aggregation, PASS shortlist size $k$, and the frozen production pCTR scorer fixed. Measuring raw lift over the merchant title as $\mathrm{Lift} = (\mathrm{pCTR}_{\mathrm{gen}} - \mathrm{pCTR}_{\mathrm{merchant}})/\mathrm{pCTR}_{\mathrm{merchant}}$ and normalizing the four-path baseline to $1.00\times$, Full MAD achieves $2.00\times$ raw offline pCTR lift (Table~\ref{tab:mad}).

\begin{table}[t]
\centering
\small
\begin{tabular}{lr}
\toprule
Generation configuration & pCTR-lift ratio \\
\midrule
Mature four-path baseline (larger LLM) & $1.00\times$ \\
Full MAD (single path, smaller LLM) & $\mathbf{2.00\times}$ \\
\quad $-$ without peer rebuttal & $1.78\times$ \\
\quad $-$ without stagnation circuit breaker & $1.63\times$ \\
\bottomrule
\end{tabular}
\caption{Offline generation quality on the frozen evaluation sample (millions of products, billions of query-product pairs; shortlist size $k$ fixed). Raw pCTR lift over merchant titles is normalized to the four-path baseline ($1.00\times$).}
\label{tab:mad}
\end{table}

We test each component via an independent single-component removal on the same frozen dataset, holding the smaller generator and all evaluation conditions fixed (the ablated rows are independent, not a cumulative removal ladder). Removing peer rebuttal lowers the lift ratio to $1.78\times$, and removing the circuit breaker lowers it to $1.63\times$, with optimization reaching its best prompt at round 13 with the circuit breaker versus round 19 (near the 20-round cap) without it. Because both systems generate comparable per-product pools ($\sim$20--32 vs.\ $\sim$30 titles) and expose identical shortlist sizes $k$ to the scorer, MAD's advantage is not an artifact of candidate-pool expansion. To test sensitivity to single-candidate score spikes and novel-text overprediction, we evaluate a 1,000-product top-traffic pilot under a smoothed, discounted Top-3 objective $(1-\gamma)\frac{1}{3}\sum_{i=1}^{3}\mathrm{pCTR}(t_{(i)})$, where $t_{(1)}, t_{(2)}, t_{(3)}$ are a product's three highest-scoring generated candidates and $\gamma$ discounts generated candidates (relative to the undiscounted merchant title) according to historical novel-text overprediction. Under this discounted objective, MAD's relative lift over the strongest query-conditioned baseline path widens from $1.49\times$ (under naive $\max_i \mathrm{pCTR}$) to $1.95\times$ ($\approx 2\times$), because weaker baselines sit closer to the overprediction floor. Controlled persona-specific evaluations independent of pCTR also improve: Grounding Guard lowers unsupported titles from $11.6\%$ to $1.8\%$, and Diversity Advocate raises historical query-intent coverage from $54\%$ to $92\%$. Because offline replay still relies on a frozen pCTR predictor prior to engagement-aware online selection, Section~\ref{sec:selection} examines online calibration directly.

\subsection{Production Compute and Fleet Efficiency}\label{sec:mad-efficiency}

\begin{table}[t]
\centering
\small
\begin{tabular}{lcc}
\toprule
Efficiency metric & Four-path & Single MAD \\
\midrule
Titles / product & $\sim$20--32 & $\sim$30 \\
Decode tokens / product & $\sim$1,000 & $\sim$600 ($-40\%$) \\
Per-token decode speed & $1.0\times$ & $3.8\times$ faster \\
Per-request decode latency & $1.0\times$ & $37\%$ lower \\
Product throughput / replica & $1.0\times$ & $25.6\times$ higher \\
Throughput / accelerator & $1.0\times$ & $40.9\times$ higher \\
Compute / product & $1.0\times$ & $35.5\times$ lower \\
Catalog accelerator-hours & $1.0\times$ & $-97.5\%$ ($40.5\times$) \\
Concurrent fleet size & $1.0\times$ & $-97.5\%$ ($40.5\times$) \\
\bottomrule
\end{tabular}
\caption{System-level offline generation efficiency comparing the four-path larger-LLM baseline against the single smaller-LLM MAD path at matched inventory scale.}
\label{tab:efficiency}
\end{table}

Table~\ref{tab:efficiency} summarizes request-level and fleet-level efficiency. Whereas the four baseline paths each decode $\sim$250 tokens in separate calls ($\sim$1,000 decoded tokens per product), MAD emits $\sim$30 titles in one call of $\sim$600 decoded tokens ($40\%$ fewer aggregate tokens; wall-clock request latency is reported per request because baseline paths can execute in parallel). Combined with $3.8\times$ faster per-token decoding on the smaller backbone, MAD reduces per-product compute by $35.5\times$, boosts product throughput per accelerator by $40.9\times$, and cuts catalog-wide accelerator-hours and concurrent fleet capacity by $97.5\%$. Because product-level throughput and fleet ratios aggregate the four-to-one call consolidation alongside the smaller backbone, they measure system-level deployment efficiency from measured per-request costs, not a prompt-only speedup.

\section{Content Integrity Assurance via Oracle Distillation}\label{sec:integrity}

Reusable title inventories require strict content-integrity gating before indexing. Cheap deterministic checks first filter malformed strings, invalid characters, length violations, missing product nouns, and policy-sensitive terms. Among structurally valid titles, semantic integrity errors occur at an observed combined prevalence below $1\%$ across minor, major, and severe categories, but carry asymmetric cost: false negatives risk misrepresenting catalog facts to shoppers, whereas false positives discard individual candidates from a $\sim$30-title product pool.

\subsection{Co-Developing the Multi-Call Teacher Oracle}\label{sec:teacher}

On a 10K natural-distribution ID benchmark covering all severities, an initial frontier prompted judge reached $5\%$ precision and $75\%$ recall. Applying APO via GEPA and APEX \citep{agrawal2026gepa,wang2026apex} improved ID metrics to $14\%$ precision and $77\%$ recall, yet disagreement clustering exposed two deeper limitations: systematic model blind spots on subtle catalog relationships and underspecified boundary rules in human annotation guidelines.

We addressed both in a coupled human--LLM calibration loop. A frontier LLM clustered recurring disagreements between model judgments and historical human labels into structured error classes for expert review. Whenever a cluster revealed ambiguous human directions or inconsistent application across raters, experts refined the annotation instructions, added explicit boundary examples, and recalibrated raters; whenever human guidance was stable but model reasoning erred, they revised the autorater prompt and rubric. Updated human judgments and model outputs were then re-compared iteratively across six primary blind spots:
\begin{enumerate}
\item \textbf{Dimension corruption:} altering or dropping pack counts, sizes, or quantities while preserving the general product category (e.g., shortening a synthetic ``4-Piece Patio Cushion Set'' to ``Patio Cushion'').
\item \textbf{Relation-word misuse:} omitting or misplacing prepositions such as ``for'' in ways that invert whether a brand names the product itself or a compatibility target (e.g., rewriting ``Replacement Filter for BrandX'' as ``BrandX Replacement Filter'').
\item \textbf{Third-party brand and model corruption:} small alphanumeric edits altering part or device compatibility while appearing visually plausible (e.g., changing ``Model 2500'' to ``Model 3500'').
\item \textbf{Hidden-brand inconsistency:} conflicting judgments when brand evidence appears only in secondary merchant metadata fields.
\item \textbf{Long-text attention decay:} missing attributes located late in long delimited catalog strings.
\item \textbf{Puffery vs.\ factual enrichment:} inconsistent support judgments between promotional phrasing and verifiable functional descriptors.
\end{enumerate}
This iterative loop converged on a stable three-pillar taxonomy: \emph{Inaccuracy}, \emph{Brand Integrity}, and \emph{Professionalism}.

To avoid treating a single deterministic LLM call as ground truth, the calibrated Teacher evaluates each candidate across 4 to 100 permuted input and ordering configurations, applying confidence-based early stopping on clear items and deeper voting on ambiguous items to reach $17\%$ precision and $89\%$ recall on the 10K ID benchmark at roughly $5\times$ the inference cost of the initial frontier judge.

\subsection{Distillation and Opportunity-Cost Analysis}\label{sec:student}

The stabilized Teacher labeled roughly 100M training and 1M held-out examples to train a compact production binary classifier whose continuous score enables recall-targeted thresholding. At the deployed threshold, the distilled student achieves $16\%$ precision and $95\%$ overall recall on the 10K ID benchmark, including $100\%$ observed recall on severe errors, while delivering $146\times$ higher evaluation throughput and using $99.9\%$ less accelerator capacity than the initial frontier judge (Table~\ref{tab:integrity}). The student's higher recall than the Teacher reflects threshold tuning on its continuous score. All $5\%$ of unflagged ID benchmark errors fall into non-severe categories (such as mild promotional puffery or minor stylistic redundancy), whereas material misrepresentations of quantity, model identity, compatibility, or brand fall under severe errors ($100\%$ observed ID recall).

\begin{table*}[t]
\centering
\small
\begin{tabular}{lcccc}
\toprule
Evaluator & ID precision & ID recall (all severities) & ID severe recall & OOD severe recall \\
\midrule
Initial frontier prompted judge & $5\%$ & $75\%$ & -- & -- \\
APO judge (GEPA + APEX) & $14\%$ & $77\%$ & -- & $0\%$ observed \\
High-fidelity multi-call Teacher Oracle & $17\%$ & $89\%$ & -- & $100\%$ observed \\
Distilled production student & $16\%$ & $95\%$ & $100\%$ observed & $100\%$ observed \\
\bottomrule
\end{tabular}
\caption{Content-integrity evaluator performance. Overall ID precision and recall are evaluated across all error severities on the 10K ID benchmark; severe-error columns report observed recall on material factual, compatibility, and brand misrepresentations (10K ID severe subset and 10K OOD benchmark with $0.6\%$ severe-error prevalence). Dashes denote cells not separately logged for early baselines.}
\label{tab:integrity}
\end{table*}

Operating at $16\%$ precision does \emph{not} discard $84\%$ of generated candidates: under low base-rate error prevalence $p$, overall candidate rejection scales by Bayes' rule as
\begin{equation}
\Pr(\text{reject}) = \frac{\mathrm{Recall} \cdot p}{\mathrm{Precision}}.
\end{equation}
On the 10K ID validation benchmark (drawn from earlier-iteration pools with slightly higher pre-gate error prevalence than the $<1\%$ production population), the distilled student retains $89.5\%$ of candidate titles ($10.5\%$ rejected), compared with $70\%$--$71\%$ retention ($\sim$$29\%$--$30\%$ rejected) under the initial $5\%$-precision frontier judge. Because each product carries multiple candidate titles into offline gating prior to PASS shortlist selection, product-level survival exceeds single-title survival even though errors correlate within ambiguous catalog records: in MAD production gating, $85.5\%$ of candidate titles pass validation and $94.9\%$ of products retain at least one validated generated alternative, leaving $5.1\%$ of products to fall back to the merchant title at the integrity gate.

\subsection{Distribution-Shift Benchmarks and 5-Month Audit}\label{sec:severe}

Generator upgrades, prompt revisions, and seasonal catalog turnover continuously shift error patterns over time. On a separate pre-gate 10K OOD benchmark containing $0.6\%$ severe errors ($\sim$60 severe cases), the APO judge flagged $0\%$ of observed severe cases because it relied on surface ID patterns without the co-developed relational and compatibility rubric, whereas both the Teacher and distilled student flagged $100\%$ of observed severe errors. Because fixed pre-gate samples cannot certify zero risk under ongoing distribution drift, AIRA operates a continuous post-gate OOD production audit inspecting $\sim$20K served examples per day via Teacher and human escalation, sampling titles that have already passed deterministic checks, policy filters, and the deployed student. Over more than five months ($\sim$3 million post-gate audited examples spanning prompt, model, and temporal shifts), this audit surfaced 6 severe misses by the student ($\sim$$2 \times 10^{-6}$ residual post-gate leak rate). Each surfaced miss triggers immediate removal of the affected asset from serving, and recurring or borderline failure patterns feed directly back into Teacher rubric refinement, fresh labeling, and periodic student refreshes. These counts are finite-sample observations under an evolving production distribution and do not imply zero residual risk.

\section{Cohort-to-Exact Retrieval with PASS}\label{sec:pass}

\subsection{Direct Fan-Out Sets the Latency Boundary}\label{sec:fanout}

We first tested scoring full generated inventories directly inside the live ad ranker. The binding engineering constraint is the marginal latency budget available to title scoring on the auction critical path: while a compact shortlist fits within budget, expanding late-stage fan-out to dozens of candidates crosses the platform's tail-latency review threshold, and historical fan-out experiments confirm steady tail-latency growth as candidate-scoring calls are added. The larger online fan-out produced no statistically significant improvement in evaluated user metrics over a compact shortlist (raw millisecond figures and internal review thresholds are proprietary). Broad candidate search therefore belongs offline, decoupled from live serving via asynchronous log-replay exports and asset-level validation metadata.

\subsection{Offline Cohort Compression and Backend Pipeline}\label{sec:pass-compress}

For products that have accumulated on the order of hundreds of historical queries, PASS combines behavioral query similarity from historical co-click distributions with semantic, task-graph, and entity representations via hierarchical agglomerative clustering to construct cohorts across multiple levels of intent specificity. Behavioral co-clicks group queries that empirically lead to similar product interactions, while semantic structure separates superficially similar phrases with distinct shopping goals; historical intent modes can also guide offline generation toward distinct buyer needs. Because e-commerce ad impressions follow a steep power-law skew across catalog items, head and torso products exceeding this query-history threshold represent a small minority of raw catalog products while capturing a substantial share of eligible impression volume; sparse and cold-start tail products remain safely on the merchant-title path without added serving latency until sufficient interaction evidence accumulates.

PASS executes offline compression across three backend stages: (1) \emph{asset ingest and storage}, which indexes merchant catalog records alongside validated generated titles and policy metadata; (2) \emph{asynchronous replay scorers}, which join historical impression logs and production features to score validated titles against each product-cohort pair and retain a top-$k$ shortlist; and (3) \emph{serving exporters}, which publish compact product-cohort shortlists to a low-latency KeyVal store.

Because cohort pruning precedes exact-query scoring, cohorts must preserve purchase intent well enough to retain query-relevant titles without requiring exact synonymy. Two certified English-language human-rater audits test this assumption using consensus or majority aggregation (excluding non-English and sensitive categories):
\begin{itemize}
\item \textbf{Boundary-stress pairwise audit:} samples $1{,}242$--$1{,}250$ English micro-level cohorts and pairs each cohort's highest-volume query with its lowest-volume assigned query, testing boundary cohesion on each cohort's weakest-supported pair.
\item \textbf{Cluster-level cohesion audit:} evaluates 500 clusters (250 random, 250 task-oriented) with traffic-weighted sampling of up to 20 queries per cluster ($\sim$10,000 queries total) to test multi-member thematic coherence.
\end{itemize}
Under a three-category rubric, raters labeled $\sim$$90\%$ of pairs and clusters \emph{same intent} (unchanged purchase objective up to word order or light paraphrase), $8\%$--$9\%$ \emph{related intent} (commercially related but differing in specificity, accessory role, or brand constraint), and only $1\%$--$1.8\%$ \emph{inconsistent/noise} (attributable to co-click collisions on broad multi-category landing pages, anomalous or automated click bursts, or lexical ambiguity). This residual noise is operationally benign because cohort routing only narrows the candidate pool; hierarchical fallback and exact-query rescoring perform final request-specific discrimination.

\subsection{Hierarchical Online Routing and Exact Choice}\label{sec:pass-retrieval}

At serving time, PASS queries the most specific micro-level cohort first, backing off sequentially to a broader top-level parent cohort, a default/global product cohort, and finally the merchant-title path if no tier resolves. Within the PASS-eligible pool, this waterfall resolves a generated shortlist for $93.5\%$ of opportunities (Table~\ref{tab:pass}). Retrieval coverage ($93.5\%$) is distinct from generated-title impression share: exact-query rescoring reintroduces the full live query alongside the merchant title, and a generated alternative still wins over half of eligible competitions.

\begin{table}[t]
\centering
\small
\begin{tabular}{lr}
\toprule
Cohort resolution tier & Share of eligible pool \\
\midrule
Micro-level intent cohort & $50.0\%$ \\
Top-level parent cohort & $27.4\%$ \\
Default / global product cohort & $16.1\%$ \\
Merchant-title fallback (no shortlist) & $6.5\%$ \\
\midrule
Any generated shortlist resolved & $\mathbf{93.5\%}$ \\
\bottomrule
\end{tabular}
\caption{PASS online routing waterfall within the PASS-eligible pool (conditional on product query-history eligibility).}
\label{tab:pass}
\end{table}

\section{Optimizer's Curse and Engagement-Aware Selection}\label{sec:selection}

Evaluated across five English-speaking markets (US, UK, CA, AU, NZ), millions of eligible products, multiple months, and billions of impressions, AIRA's generated candidates win final exact-query competition more than half the time when available and produce statistically significant gains in both clicks and long clicks (treated as operational outcomes because global deployment is not a randomized holdout; exact effect sizes and traffic allocations are withheld). Inspecting calibration across serving states, however, revealed a systematic selection distortion when maximizing a mature pCTR model over generated candidates.

\subsection{Observational Concentration and Randomized Inventory Expansion}\label{sec:selection-inventory}

Write candidate $i$'s predicted click-through rate as $\hat{p}_i = p_i + \epsilon_i$, where $p_i$ is true click propensity and $\epsilon_i$ is prediction error, under selector $i^* = \arg\max_i \hat{p}_i$. When generated titles carry different error variance or distributional support from the mature merchant titles on which the pCTR predictor was trained, maximization favors candidates with positive $\epsilon_i$. For any served impression slice, we define relative pCTR calibration error as
\begin{equation}
E_{\mathrm{rel}} = \frac{\widehat{\mathrm{CTR}} - \mathrm{CTR}}{\widehat{\mathrm{CTR}}},
\end{equation}
where $\widehat{\mathrm{CTR}}$ and $\mathrm{CTR}$ are mean predicted and realized click-through rates. Across score ranges, generated titles display persistent relative overprediction without monotonic inflation in the high-score tail; larger absolute probability gaps at higher predicted CTRs should not be conflated with increasing fractional miscalibration.

\begin{figure}[t]
\centering
\includegraphics[width=\linewidth]{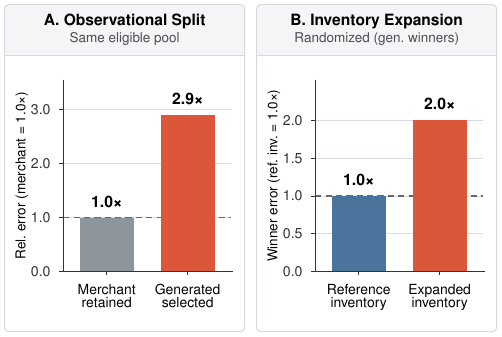}
\caption{Empirical evidence for the Optimizer's Curse; each panel normalizes to its own $1.0\times$ reference group. (A) Observational split within AIRA-eligible traffic: relative to merchant-retained winners ($1.0\times$), generated-selected winners exhibit $2.9\times$ calibration error. (B) Contemporaneous randomized inventory experiment restricted to generated-title winners: re-normalizing the reference generated inventory's winner error to $1.0\times$, expanding the generated inventory doubles winner calibration error to $2.0\times$.}
\label{fig:optimizer}
\end{figure}

\begin{table*}[t]
\centering
\small
\begin{tabular}{llp{0.50\textwidth}l}
\toprule
Arm & Scoring family & Public technical outcome & Status \\
\midrule
Control & pCTR-only & Reference regime; elevated generated-winner pCTR bias and increased short clicks & Shared control \\
Arm 1 & Additive ($\mathrm{pCTR} + \mathrm{pLPE}$) & Detailed non-deployed arm outcome withheld & Tested arm \\
Arm 2 & Multiplicative ($\mathrm{pCTR} \times \mathrm{pLPE}$) & Detailed non-deployed arm outcome withheld & Tested arm \\
Arm 3 & Nonlinear ($\mathrm{pCTR}, \mathrm{pLPE}$) & Detailed non-deployed arm outcome withheld & Tested arm \\
Arm 4 & Pool-relative pLPE-aware & Near-zero pCTR selection bias; small pLPE calibration-bias increase; reduced short clicks & Deployed \\
\bottomrule
\end{tabular}
\caption{Contemporaneous randomized multi-arm online experiment for late-stage title selection. Four engagement-aware scoring families were tested simultaneously against a shared pCTR-only control; all reported deployed-arm effects are statistically significant under two-sided testing at the $95\%$ confidence level.}
\label{tab:engagement}
\end{table*}

Figure~\ref{fig:optimizer} evaluates two distinct questions, using separate panel normalizations that should not be conflated across panels:
\begin{enumerate}
\item \textbf{Where does error concentrate under deployed selection? (Panel A).} Partitioning impressions where AIRA candidates are available by the selector's winner and normalizing merchant-retained calibration error to $1.0\times$, generated-selected impressions exhibit $2.9\times$ relative calibration error. Because the selector determines the winning state, this comparison is observational: it establishes that excess overprediction concentrates when generated titles win.
\item \textbf{Does expanding the generated inventory worsen winner calibration? (Panel B).} In a contemporaneous randomized online experiment holding the serving and scoring stack fixed, we compare a reference generated inventory against an expanded generated inventory. Restricting both arms to generated-title winners, where the reference arm ($1.0\times$) already reflects the elevated generated-winner error regime, expanding the inventory doubles selected-winner calibration error to $2.0\times$ ($+100\%$ over the reference generated winners). Because expansion modifies both candidate count and candidate composition, this randomized contrast isolates the effect of the expanded inventory configuration as a whole, not candidate count alone.
\end{enumerate}

\paragraph{Logging constraints and claim boundaries.}
Because production logs retain pCTR only for the winning title, four diagnostic analyses cannot be reconstructed retrospectively: all-candidate versus winner calibration, generated-loser calibration, winner error as a function of exact candidate count within one fixed inventory, and a pure-$k$ candidate-count ablation. Figure~\ref{fig:optimizer} supports three bounded conclusions: (1) generated titles exhibit greater pCTR overprediction than mature merchant titles; (2) under deployed selection, excess calibration error concentrates observationally when generated titles win; and (3) expanding the generated inventory causally doubles selected-winner calibration error under a fixed serving and scoring stack. This does not imply that pCTR optimization is harmful in general, only that maximizing a mature predictor over a distribution-shifted generated inventory amplifies winner overprediction unless paired with post-click quality signals.

\subsection{Engagement-Aware Selection}\label{sec:engagement}

Elevated winner overprediction under pCTR-only selection manifests behaviorally as an increase in \emph{short clicks}, defined as rapid post-click abandonment below a fixed production dwell-time threshold, a standard proxy for click dissatisfaction \citep{kim2014dwell}. Candidates with optimistic click predictions win selection by attracting clicks whose landing pages fail to satisfy user intent.

To incorporate post-click quality directly into selection, we pair pCTR with predicted Landing Page Experience (pLPE), a production model estimating the likelihood of sustained post-click user satisfaction, in a contemporaneous five-arm randomized online experiment sharing a pCTR-only control (Table~\ref{tab:engagement}). The four treatment arms test distinct functional families: additive ($\mathrm{pCTR} + \mathrm{pLPE}$), multiplicative ($\mathrm{pCTR} \times \mathrm{pLPE}$), general nonlinear combination, and a \emph{pool-relative pLPE-aware} formulation that evaluates candidates relative to their product's competing candidate pool. Corporate legal constraints preclude publishing exact scoring transformations, feature interactions, weights, and commercial rankings among non-deployed arms.

Under two-sided testing at the $95\%$ confidence level, the deployed pool-relative pLPE-aware rule reduces pCTR selection bias to near zero, introduces only a small increase in pLPE calibration bias, and significantly reduces the short-click increase observed under pCTR-only selection. Relative to aggressive pCTR-only selection, enforcing post-click quality moderates the generated-title win rate by trading away uncalibrated, low-engagement clicks driven by overpredicted candidates. Net gains in both total clicks and long clicks remain statistically significant relative to the merchant-only baseline while winner miscalibration stays controlled.

\section{End-to-End Deployment Lessons}\label{sec:discussion}

\paragraph{Generation quality and selector reliability are coupled.}
MAD's $2.00\times$ offline lift reflects large inventory gains at fixed shortlist budget $k$ under a frozen scorer, while the randomized inventory experiment shows that expanded candidate inventories can double selected-winner calibration error under an unchanged selector. Stronger offline generation is necessary, yet insufficient without end-to-end evaluation of the downstream selection policy.

\paragraph{Expensive reasoning should compile into static serving state.}
AIRA applies one architectural compression pattern across all three offline stages: multi-agent debate compiles into a single smaller-model prompt; 4--100-call Teacher ensembling compiles into a single-pass student classifier; and broad historical replay compiles into top-$k$ cohort KeyVal entries. Paying compute upfront succeeds when the live auction path consumes only compact, reusable state.

\paragraph{Approximate early, decide exact late.}
Cohort routing ($93.5\%$ eligible coverage) only needs to narrow $\sim$30 candidates to $k$ intent-consistent options within millisecond budgets; reintroducing the exact query alongside the merchant title in the final engagement-aware selector preserves request-level precision and user satisfaction.

\paragraph{Human--LLM calibration must treat guidelines and models jointly.}
Automatic prompt optimization alone improved in-distribution integrity precision ($5\% \to 14\%$) yet missed every severe error on the OOD shift benchmark ($0\%$ observed) because ambiguous rater instructions and model blind spots co-occurred. Clustering disagreements to co-evolve human guidelines and the Teacher rubric, then distilling for recall and pairing the student with continuous 20K/day OOD auditing, was necessary to catch severe errors under distribution shift.

\section{Limitations}\label{sec:limitations}

Our empirical evidence covers five English-speaking markets, leaving morphologically rich languages and cross-cultural shopping norms outside scope. In offline generation, MAD's $2.00\times$ lift represents a system-replacement comparison (one smaller-LLM prompt vs.\ four larger-LLM paths) under a frozen offline pCTR scorer, distinct from an isolated same-model prompt ablation or realized online CTR lift. On the retrieval side, PASS requires hundreds of historical queries per product for stable behavioral co-click clustering, leaving cold-start and sparse long-tail products on static merchant titles until semantic-only cold-start routing is introduced. For content integrity, $100\%$ observed severe-error recall on 10K ID and 10K OOD benchmarks and 6 severe misses across 3M continuous OOD audits provide finite-sample evidence, not zero underlying risk. Finally, winner-only pCTR logging, joint count-and-composition shifts in the inventory experiment, non-randomized global rollout reporting, and withheld proprietary telemetry limit external replication.

\section{Conclusion}\label{sec:conclusion}

Deploying LLM-generated product titles in web-scale e-commerce advertising requires co-designing offline generation, safety validation, low-latency retrieval, and calibrated online selection. In AIRA, MAD replaces a mature four-path larger-model baseline with one smaller-model prompt ($2.00\times$ offline pCTR lift, $97.5\%$ lower catalog accelerator-hours), oracle distillation yields an integrity gate with $95\%$ overall ID recall and $100\%$ observed ID and OOD severe-error recall at $146\times$ the throughput of the initial frontier judge, and PASS resolves compact cohort shortlists for $93.5\%$ of eligible traffic within strict auction latency bounds. Live deployment also exposes an Optimizer's Curse when maximizing noisy pCTR predictions over generated titles, which AIRA mitigates via pool-relative pLPE selection validated in a randomized online experiment while preserving $>50\%$ eligible win rates and statistically significant click and long-click improvements across billions of impressions.

\section*{Ethical Statement}

LLM-generated ad copy can hallucinate product specifications, distort brand or compatibility claims, and incentivize clickbait. AIRA mitigates content risk through catalog-grounded prompting, deterministic policy checks, recall-tuned oracle distillation, automatic merchant-title fallback, and continuous 20K/day OOD human/Teacher auditing with rapid removal of flagged assets. Offline title generation relies exclusively on merchant catalog metadata and aggregated query cohorts without user-level personally identifiable information. Pairing pCTR with pLPE in online selection directly discourages deceptive clickbait by aligning title selection with satisfied post-click user outcomes.

\section*{Acknowledgments}

We thank Alejandro Queiruga, Alok Manchanda, Angel Yu, Chen Wang, Chuck Zhang, Han Xu, Jay Tapadiya, Jiadi Yang, Jian Li, Jinyuan Li, Kaichen Tang, Kuang Chen, Liu Yang, Sam Lu, Siva Gorantla, Smit Shah, Srihari Wuntakal, Srinath Narayanan, Yu Liu, and Zizhen Jiang for their engineering, modeling, and evaluation contributions to AIRA. We also thank Adam Juda, Jyotika Prasad, Lan Nie, Myles Sussman, Prunthaban Kanthakumar, Ramakrishnan Kandhan, Ramakrishnan Srikant, Shashi Thakur, Sugato Basu, and Tao Huang for their technical leadership, guidance, and support, as well as the broader partner teams across Google Ads who supported this work.

\bibliography{references}
\end{document}